\documentclass[journal,twoside,web]{ieeecolor}
\usepackage{tmi}
\usepackage{cite}
\usepackage{amsmath,amssymb,amsfonts}
\usepackage{algorithmic}
\usepackage{graphicx}
\newcommand{\GroupMedSAMLogo}{\includegraphics[width=\logowidth]{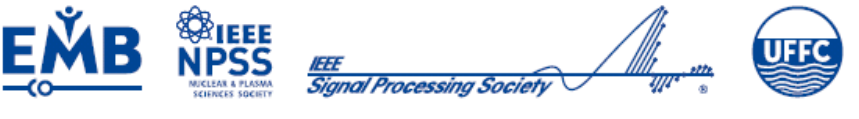}}
\usepackage{textcomp}
\usepackage{float}

\usepackage{placeins}
\usepackage{multirow}

\usepackage{url}
\usepackage{microtype} 
\makeatletter
\@ifundefined{IEEEbibitemsep}{}{}
\makeatother

\usepackage{booktabs}

\makeatletter
\let\NAT@parse\undefined
\makeatother

\usepackage{hyperref}
\hypersetup{
    colorlinks=true,
    citecolor=red,
    linkcolor=blue,
    urlcolor=black
}

\def\BibTeX{{\rm B\kern-.05em{\sc i\kern-.025em b}\kern-.08em
    T\kern-.1667em\lower.7ex\hbox{E}\kern-.125emX}}
\begin{document}
\bstctlcite{TMIcontrol}

\title{GroupMedSAM: Lightweight Text-Guided Medical Image Segmentation via Group Fusion}
\author{Anghong Du, Nay Aung, Theodoros N. Arvanitis, Colin Watts, Jonathan N. Townend, Richard P. Steeds, \\Joao A. C. Lima, Steffen E. Petersen, Alastair K. Denniston, Alejandro F. Frangi, Le Zhang
\thanks{Anghong Du, Theodoros N. Arvanitis and Le Zhang are with the School of Engineering, College of Engineering and Physical Sciences, University of Birmingham, Edgbaston, Birmingham, UK.}
\thanks{Nay Aung, Steffen E. Petersen are with William Harvey Research Institute, NIHR Barts Biomedical Research Centre, Queen Mary University London, and Barts Heart Centre, St Bartholomew's Hospital, Barts Health NHS Trust, West Smithfield, London, UK.}
\thanks{Jonathan N. Townend and Richard P. Steeds are with Department of Cardiovascular Sciences, College of Medicine and Health, University of Birmingham, Edgbaston, Birmingham, UK.}
\thanks{Colin Watts is with Department of Cancer and Genomic Sciences, College of Medicine and Health, University of Birmingham, UK.}
\thanks{Joao A. C. Lima is with Division of Cardiology, Johns Hopkins University School of Medicine, Baltimore, Maryland, US.}
\thanks{Alastair K. Denniston is with Department of Applied Health Sciences, College of Medicine and Health, University of Birmingham, UK.}
\thanks{Alejandro F. Frangi is with the Department of Computer Science, Faculty of Science and Engineering, and the Division of Informatics, Imaging and Data Science, Faculty of Biology, Medicine, and Health, The University of Manchester, Manchester, UK.}
\thanks{Corresponding Author: Le Zhang (l.zhang.16@bham.ac.uk)}}

\maketitle

\begin{abstract}
Medical images often contain nested anatomical structures or multiple pathological targets within the same region, and geometric cues may not be sufficient to uniquely identify the intended segmentation target. Text can convey target identity without repeated spatial interaction, but enabling text guidance in a pretrained, geometry-prompted segmentation model remains challenging. We propose GroupMedSAM, a parameter-efficient framework that enables class-specific text-guided segmentation with LiteMedSAM. Keeping LiteMedSAM and BiomedCLIP text encoder frozen, we train only a 4.64M-parameter, dataset-specific adapter. Our approach first organizes image features into spatially informed visual memories through hierarchical competitive grouping, independently of the target text. A text-conditioned readout then retrieves target-relevant information from these memories and combines it with individual memory representations to generate cooperative soft prompts for the frozen mask decoder. This design connects independently encoded visual and textual features without requiring an additional large, jointly pretrained vision–language encoder.
Across five medical datasets, GroupMedSAM achieves higher mean Dice than LiteMedSAM, SAM3, and dataset-adapted OpenWorldSAM, consistently outperforms standard cross-attention fusion, and achieves competitive performance with dataset-trained BiomedParse, while achieving substantially greater computational efficiency. Controlled target-pair confusion analyses and bounding-box perturbation experiments highlight the value of explicit textual target specification in spatially ambiguous medical regions. These findings demonstrate the effectiveness of lightweight adaptation for extending pretrained medical segmentation models to text-guided segmentation.
The code will be made publicly available upon acceptance at \url{https://github.com/AnghongDu/GroupMedSAM}.
\end{abstract}

\begin{IEEEkeywords}
Foundation model adaptation, Text-guided segmentation, Medical image segmentation.
\end{IEEEkeywords}

\section{Introduction}
\label{sec:introduction}

\IEEEPARstart{M}{edical} image segmentation plays an important role in clinical image analysis, supporting anatomical assessment, disease diagnosis, and treatment planning. Recent advances in foundation models, particularly the Segment Anything Model (SAM) \cite{sam} and its medical adaptations such as MedSAM \cite{medsam} and LiteMedSAM \cite{litemedsam}, have enabled flexible segmentation through geometric prompts, including bounding boxes and points. Despite their effectiveness, geometric prompts primarily specify spatial locations rather than explicitly identifying the intended segmentation target. This distinction becomes important in medical images, where nested anatomical structures or multiple pathological targets may occupy the same region. For example, the left ventricular cavity and myocardium in cardiac MRI, or the optic cup and optic disc in fundus images, may be enclosed by a shared bounding box. In such cases, a single geometric prompt may not uniquely determine which structure should be segmented. Although additional positive and negative points can help resolve this ambiguity, they may require repeated manual interaction. Text prompts offer an alternative by directly specifying target identity, allowing different anatomical or pathological structures to be queried without providing separate spatial prompts.

Text-guided segmentation has consequently attracted increasing attention in medical imaging. Large-scale models such as BiomedParse \cite{biomedparse}, SAM3 \cite{sam3}, SEEM \cite{seem}, and IMIS-Net \cite{imis} demonstrate the potential of textual descriptions for specifying segmentation targets. However, their substantial model sizes and training requirements motivate the development of more parameter-efficient alternatives. One promising direction is to extend pretrained segmentation foundation models with lightweight text-guided adapters while preserving their original segmentation capabilities. Existing approaches have explored different strategies for introducing language guidance into SAM-family models. 
MedCLIP-SAM \cite{medclipsam}, for example, converts text-associated visual responses into geometric prompts, whereas TextSAM-EUS \cite{textsam} and OpenWorldSAM \cite{openworldsam} investigate generating prompt representations directly without explicit geometric prompts. These studies demonstrate the feasibility of parameter-efficient text adaptation. An important consideration in such adaptation is how to integrate target-specific textual features with image-specific visual features to guide a frozen decoder.

Existing models such as BiomedParse, SEEM, IMIS-Net, and SAM3 learn visual–textual interactions during segmentation model training, whereas OpenWorldSAM leverages a large, jointly pretrained vision–language model BEiT-3 to obtain image-conditioned textual representations. However, when visual and textual representations are obtained from independently pretrained encoders, they are not explicitly aligned with each other. Moreover, a text embedding alone does not specify the visual appearance or spatial location of the corresponding target in the current image. Standard cross-attention provides a natural way to associate textual queries with dense image features. However, medical images often contain multiple segmentation targets, and querying each target requires repeating cross-modal attention over the entire feature grid, even though the underlying visual content remains unchanged.

To address these limitations, we propose \textbf{GroupMedSAM}, a parameter-efficient adaptation framework that enables class-specific text-guided segmentation using a frozen LiteMedSAM model and a frozen BiomedCLIP text encoder. The central idea is to decouple \textbf{text-independent visual memory construction} from \textbf{text-conditioned memory reading}. Through hierarchical competitive grouping, dense image features are organized into a compact set of visual memories, with spatial information incorporated through assignment-weighted positional embeddings. These memories can be constructed once and reused across different target queries, avoiding repeated cross-modal attention over the entire image feature grid. To establish the correspondence between textual queries and visual memories, we combine learned content-based attention with semantic similarity for target-conditioned memory reading. The retrieved representation is subsequently integrated with individual visual memories to generate cooperative soft prompts compatible with the frozen segmentation decoder.

We evaluate GroupMedSAM on five medical image segmentation datasets covering cardiac structures, retinal anatomy, and pathological targets. Across these datasets, GroupMedSAM achieves higher mean Dice scores than LiteMedSAM, SAM3, and dataset-adapted OpenWorldSAM, while demonstrating competitive performance relative to BiomedParse trained on the corresponding datasets, despite its substantially smaller total model size. Comparisons with alternative fusion strategies, including global pooling and standard cross-attention, further demonstrate the effectiveness of the proposed visual memory construction and prompting mechanism. Beyond conventional segmentation benchmarks, controlled target-pair confusion analyses and bounding-box perturbation experiments reveal the dependence of geometric prompting on accurate spatial guidance and highlight the value of explicit textual target specification in spatially ambiguous medical regions.

The contributions of this paper are summarized as follows:
\begin{itemize}
\item We propose GroupMedSAM, a parameter-efficient adaptation framework that extends a pretrained geometry-prompted medical segmentation model to support class-specific text-guided segmentation. By keeping LiteMedSAM and the BiomedCLIP text encoder frozen, the framework requires only a dataset-specific adapter with 4.64M trainable parameters.

\item We introduce a visual memory-based prompting mechanism that decouples text-independent visual information organization from text-conditioned interaction. Hierarchical competitive grouping constructs multiple spatially informed visual memories, which can be reused across different target queries. This design replaces repeated dense cross-modal interactions with compact memory readout and enables the generation of target-specific cooperative soft prompts for the frozen backbone.

\item Through comprehensive evaluations across five medical datasets spanning MRI, CT, and fundus imaging, we demonstrate that lightweight text adaptation can achieve a favorable balance between segmentation accuracy and computational efficiency. Consistent improvements over alternative fusion strategies support the effectiveness of the proposed visual memory mechanism, while controlled target-pair confusion analyses highlight the advantage of textual target specification in distinguishing spatially ambiguous segmentation targets.
\end{itemize}

\begin{figure}[!t]
\centering
\includegraphics[width=\columnwidth]{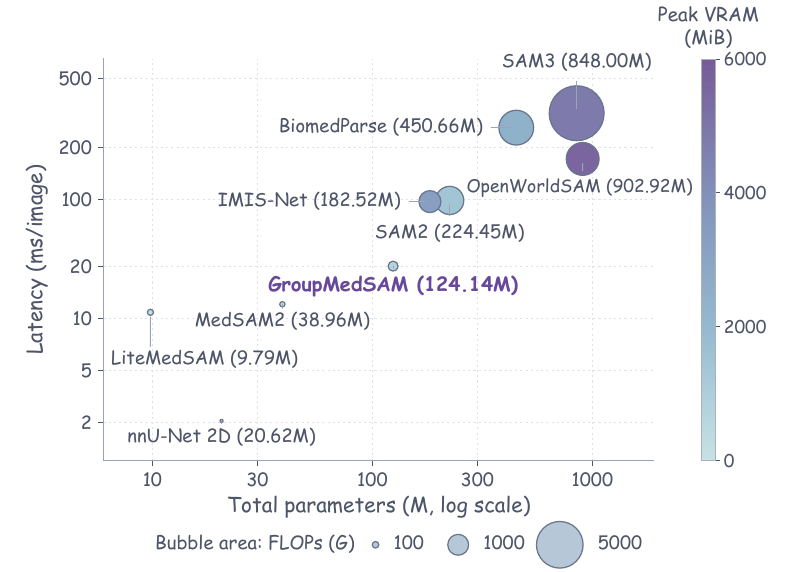}
\caption{Comparison of model size and online inference efficiency. Bubble area represents FLOPs, and color indicates peak GPU memory usage. Measurements are performed on an RTX 4090 with FP32 precision and a batch size of 1 for three cardiac targets per image, including online text encoding for text-guided models. OpenWorldSAM and GroupMedSAM have 4.48M and 4.64M trainable parameters, respectively. nnU-Net is evaluated using a single patch.}
\label{fig:online-efficiency}
\end{figure}

\section{Related Work}
\label{sec:related_work}

\subsection{Promptable Medical Image Segmentation}

The Segment Anything Model (SAM) \cite{sam} established a general framework for promptable image segmentation, allowing users to specify targets through geometric inputs such as points and bounding boxes. Its success has motivated extensive adaptation to medical imaging. MedSAM \cite{medsam} and SAM-Med2D \cite{sammed2d} adapt SAM to diverse medical imaging modalities through domain-specific training, while LiteMedSAM \cite{litemedsam} reduces computational requirements for more efficient medical segmentation. SAM2 \cite{sam2} extends promptable segmentation from images to videos, with MedSAM2 \cite{medsam2} further adapting this capability to volumetric medical images and medical videos. Beyond geometric prompting, UniverSeg \cite{universeg} conditions segmentation on support image--mask pairs. These approaches provide flexible segmentation interfaces based on spatial annotations or reference examples.

Recent advances in promptable segmentation have extended the range of supported prompts to natural language. SEEM \cite{seem} learns a shared visual-semantic space to accommodate different types of visual and textual prompts within a unified segmentation framework, while SAM3 \cite{sam3} extends promptable segmentation through concept-based textual and visual guidance. In medical imaging, BiomedParse \cite{biomedparse} is a biomedical foundation model for joint segmentation, detection, and recognition across multiple imaging modalities, using text descriptions to identify target structures. IMIS-Net \cite{imis} supports multiple forms of interaction, including text, point, and box prompts. However, the relatively large model sizes of these approaches motivate research into methods that introduce text guidance into existing segmentation backbones with lower adaptation and deployment costs.

\subsection{Text-guided Adaptation of SAM-based Models}

A line of research introduces language guidance into SAM-based segmentation through intermediate geometric prompts. Grounded-SAM \cite{groundedsam} combines open-vocabulary object detection with SAM, converting textual queries into bounding boxes that are subsequently used for segmentation. In medical imaging, MedCLIP-SAM \cite{medclipsam} exploits vision-language alignment to generate text-conditioned saliency maps from which geometric prompts are derived. These approaches enable text-guided segmentation without requiring users to manually provide geometric prompts. However, their segmentation performance remains dependent on the accuracy of intermediate geometric localization. An alternative direction explores learning text-conditioned prompt representations that interact more directly with the segmentation network.

Recent studies have explored integrating textual information into SAM-family models through prompt learning and cross-modal adaptation. TextSAM-EUS \cite{textsam} combines BiomedCLIP-based text prompt learning with LoRA adaptation of SAM for pancreatic tumor segmentation in endoscopic ultrasound, enabling segmentation without manual geometric prompts at inference. DescriptorMedSAM \cite{descriptormedsam} incorporates structured anatomical descriptions through cross-attention and multi-scale visual feature fusion, demonstrating the usefulness of combining organ identity with shape and location information. These methods illustrate different ways of incorporating semantic information into medical segmentation, but differ in their adaptation strategies and the interactions learned between text and visual features.

A closely related direction preserves pretrained segmentation components and learns lightweight adapters for text prompting. F-TPA-SAM2 \cite{ftpasam2} keeps the SAM2 backbone and FetalCLIP text encoder frozen, using a low-rank text-to-prompt adapter to generate segmentation guidance for fetal ultrasound.  OpenWorldSAM \cite{openworldsam} similarly freezes SAM2 and a pretrained vision-language encoder, employing BEiT-3 to obtain image-conditioned language representations and a lightweight prompting transformer to interact with SAM2 image features. These studies demonstrate that text-guided segmentation can be achieved without fine-tuning the pretrained segmentation backbone. However, their mechanisms for constructing text-conditioned prompts differ. F-TPA-SAM2 generates prompts directly from textual representations without incorporating image features into prompt generation, whereas OpenWorldSAM incorporates visual information through a jointly pretrained multimodal encoder and subsequent cross-attention with SAM2 features. In contrast, GroupMedSAM constructs spatially informed visual memories directly from frozen LiteMedSAM image features, which can be reused across different target queries, and integrates independently encoded text through a text-conditioned readout.

\subsection{Visual Grouping and Cross-modal Fusion}

Visual grouping provides a means of organizing dense image representations into a smaller set of informative tokens. Slot Attention \cite{slotattention} introduces a competitive soft assignment mechanism through which a fixed set of latent slots iteratively aggregates input features into object-centric representations. GroupViT \cite{groupvit} introduces hierarchical visual grouping through learnable group tokens and Gumbel-Softmax-based assignment, progressively aggregating image regions into semantic representations through image-text contrastive learning. In contrast, GroupMedSAM employs hierarchical competitive soft assignment, with each grouping stage retaining access to the original dense image features. Rather than learning groups to represent semantic regions, GroupMedSAM allows visual features to be aggregated independently of the target text, without requiring individual groups to correspond to specific semantic categories. The resulting representations are enriched with spatial information through assignment-weighted positional encoding, forming reusable visual memories from which target-relevant information is selectively retrieved according to subsequent text queries.

Existing image-text fusion approaches \cite{openworldsam,descriptormedsam} employ cross-attention to integrate textual queries with dense visual features. GroupMedSAM instead performs text-conditioned memory reading over compact, reusable visual memories, reducing the computational cost of repeated cross-modal interactions across different target queries.

\section{Method}
\label{sec:method}

\begin{figure*}[!t]
\centering
\includegraphics[width=\textwidth]{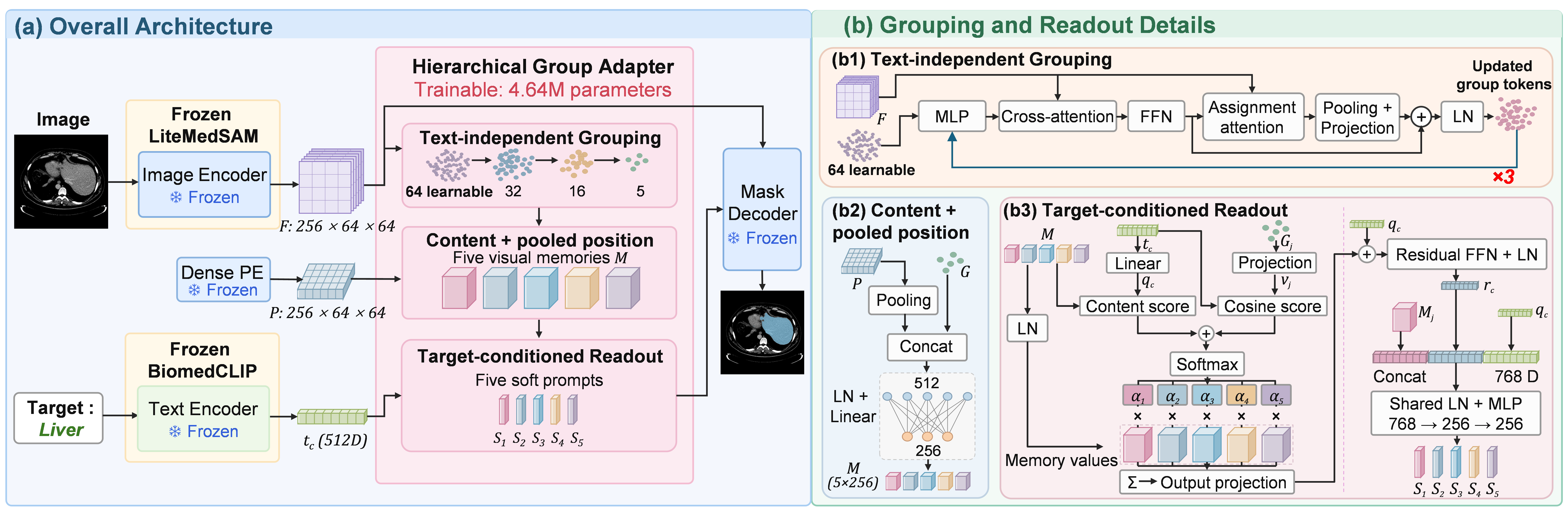}
\caption{Overview of GroupMedSAM. (a) Overall architecture with text-independent visual memory construction and target-conditioned soft prompt generation. (b) Details of the proposed adapter, including (b1) hierarchical competitive grouping ($64\to32\to16\to5$), (b2) visual memory construction with pooled positional encodings, and (b3) text-conditioned memory reading and generation of five cooperative soft prompts.}
\label{fig:pipline}
\end{figure*}

\subsection{Problem Setting}
\label{sec:problem_setting}

Let $I_i$ denote the $i$-th medical image and $\mathcal{C}$ the set of target classes defined for a given dataset. For each image, let $\mathcal{C}_i \subseteq \mathcal{C}$ denote the set of target classes for which valid annotations are available. Each target class $c \in \mathcal{C}_i$ is associated with a binary segmentation mask $y_{i,c} \in \{0,1\}^{H \times W}$ and a class-specific text prompt $\mathcal{T}_c$, where $H$ and $W$ denote the spatial dimensions of the image and its corresponding mask. Each image can therefore be associated with multiple text-guided segmentation queries, represented as $(I_i,\mathcal{T}_c,y_{i,c})$. During training, the text prompt $\mathcal{T}_c$ is constructed using the template ``segmentation mask for \{class name\}''.

The objective is to learn a text-conditioned segmentation mapping $\mathcal{F}:(I_i,\mathcal{T}_c)\mapsto\hat{y}_{i,c}$, where $\hat{y}_{i,c}$ denotes the predicted segmentation mask for target class $c$. During training, the corresponding ground-truth mask $y_{i,c}$ provides segmentation supervision. During inference, only the input image $I_i$ and the target text prompt $\mathcal{T}_c$ are required. For multiple target queries associated with the same image, the image features and text-independent visual memories can be computed once and shared across all queries. For notational simplicity, the image index $i$ is omitted in the following formulation.

\subsection{Framework Overview}

Given an input image $I$, the frozen LiteMedSAM image encoder extracts dense visual features $F \in \mathbb{R}^{d \times h \times w}$, with the corresponding positional encoding denoted by $P \in \mathbb{R}^{d \times h \times w}$, where $d=256$ and $h=w=64$. The frozen BiomedCLIP text encoder encodes the text prompt $\mathcal{T}_c$ into a unit-normalized embedding $t_c \in \mathbb{R}^{512}$, which is further projected to $q_c=\phi_t(t_c)\in\mathbb{R}^{d}$ through a learnable projection $\phi_t$.

As illustrated in Fig.~\ref{fig:pipline}, the overall framework is formulated as:
\begin{equation}
\begin{aligned}
(M,V) &= \mathcal{G}(F,P),\\
r_c &= \mathcal{R}(M,V,t_c,q_c),\\
S_c &= \mathcal{H}(M,r_c,q_c),\\
\ell_c &= \mathcal{D}(F,P,e_{\varnothing},S_c),
\end{aligned}
\end{equation}
where $\mathcal{G}$ denotes the text-independent visual memory construction module, which produces a spatially informed memory bank $M\in\mathbb{R}^{K\times d}$ and its corresponding visual descriptor bank $V\in\mathbb{R}^{K\times512}$, with $K=5$ denoting the number of final groups. The text-conditioned memory reading module $\mathcal{R}$ retrieves target-relevant information to obtain $r_c\in\mathbb{R}^{d}$. The cooperative prompt generation module $\mathcal{H}$ combines $M$, $r_c$, and $q_c$ to generate the soft prompts $S_c\in\mathbb{R}^{K\times d}$. The frozen LiteMedSAM mask decoder $\mathcal{D}$ receives these prompts together with $F$, $P$, and the pretrained no-mask embedding $e_{\varnothing}$ to produce segmentation logits $\ell_c$, from which the predicted mask $\hat{y}_c$ is obtained.
Only the 4.64M parameters of the proposed adapter are optimized during training, while all pretrained components remain frozen.

\subsection{Text-independent Visual Grouping and Memory Construction}
\label{sec:method_grouping}

The dense visual features $F$ are flattened into $N=hw$ spatial tokens of dimension $d$, where $N=4096$. We construct visual memories through a hierarchical grouping process with three successive stages. Let $K_0=64$ denote the number of initial learnable group tokens and $K_s$ the number of group tokens at stage $s\in\{1,2,3\}$. The default configuration adopts $K_1=32$, $K_2=16$, and $K_3=K=5$. Each stage takes the group tokens from the preceding stage and the original dense visual features as inputs, allowing all grouping stages to access the full spatial feature grid. The final five groups thus retain access to evidence at every image position.

At each grouping stage $s$, a learnable MLP operates along the group dimension to map the preceding $K_{s-1}$ group tokens to $K_s$ tokens. Let $x_p^{(s)}\in\mathbb{R}^{d}$ denote the normalized visual feature at spatial position $p\in\{1,\ldots,N\}$. The projected group tokens serve as queries in cross-attention, while the normalized visual features provide the key and value inputs. Cross-attention followed by a feed-forward residual block produces the context-enriched group tokens $C_j^{(s)}\in\mathbb{R}^{d}$, where $j\in\{1,\ldots,K_s\}$ indexes the groups at stage $s$.

Each spatial feature is softly assigned across the $K_s$ groups. The assignment logits, assignment weights, and pooling weights are computed as:

\begin{equation}
\begin{aligned}
L_{jp}^{(s)}
&=\frac{10}{\sqrt{d}}
\left\langle
\phi_Q^{(s)}(C_j^{(s)}),
\phi_K^{(s)}(x_p^{(s)})
\right\rangle,\\
A_{jp}^{(s)}
&=\frac{\exp L_{jp}^{(s)}}
{\sum_{k=1}^{K_s}\exp L_{kp}^{(s)}},
\quad
W_{jp}^{(s)}
=\frac{A_{jp}^{(s)}}
{\sum_{u=1}^{N}A_{ju}^{(s)}+\epsilon},
\end{aligned}
\end{equation}
where $\phi_Q^{(s)}$ and $\phi_K^{(s)}$ denote the learnable query and key projections of the assignment module at stage $s$, respectively. $L_{jp}^{(s)}$ measures the similarity between group $j$ and spatial feature $p$, with a scaling factor of $10/\sqrt{d}$. The softmax is applied along the group dimension, such that $\sum_{j=1}^{K_s}A_{jp}^{(s)}=1$ for each spatial position $p$. The assignment weights are subsequently normalized along the spatial dimension to obtain the pooling weights $W_{jp}^{(s)}$, where $\epsilon=10^{-6}$.

The updated group token is obtained by aggregating the assigned visual features and incorporating the corresponding context-enriched token through a residual connection:
\begin{equation}
T_j^{(s)}
=\operatorname{LN}\left(
C_j^{(s)}+
\phi_O^{(s)}\left(
\sum_{p=1}^{N}
W_{jp}^{(s)}\phi_V^{(s)}(x_p^{(s)})
\right)
\right),
\end{equation}
where $\phi_V^{(s)}$ and $\phi_O^{(s)}$ denote the stage-specific value and output projections, respectively, and $\operatorname{LN}$ denotes layer normalization. The resulting tokens $T_j^{(s)}\in\mathbb{R}^{d}$ serve as the group inputs to the subsequent grouping stage.

To incorporate spatial information into the final group representations, we aggregate the dense positional encoding $P$ using the pooling weights from the final grouping stage. Let $G_j=T_j^{(3)}$ denote the final group token and $P_p\in\mathbb{R}^{d}$ the positional encoding at spatial position $p$. For each final group $j\in\{1,\ldots,K\}$, we construct:
\begin{equation}
\begin{aligned}
\bar{P}_j
&=\sum_{p=1}^{N}W_{jp}^{(3)}P_p,\\
M_j
&=\phi_{\mathrm{mem}}
\left(\operatorname{LN}([G_j;\bar{P}_j])\right),\\
v_j
&=\nu\left(\phi_{\mathrm{sem}}
(\operatorname{LN}(G_j))\right),
\end{aligned}
\end{equation}
where $\bar{P}_j\in\mathbb{R}^{d}$ denotes the assignment-weighted positional encoding and $[\cdot;\cdot]$ denotes feature concatenation. The learnable projection $\phi_{\mathrm{mem}}:\mathbb{R}^{2d}\rightarrow\mathbb{R}^{d}$ combines the visual content and positional information into a spatially informed memory $M_j$. In parallel, $\phi_{\mathrm{sem}}:\mathbb{R}^{d}\rightarrow\mathbb{R}^{512}$ projects the final group token into the dimensionality of the text embedding, and $\nu$ denotes unit-length normalization. The resulting memories $M_j$ and visual descriptors $v_j$ form the banks $M\in\mathbb{R}^{K\times d}$ and $V\in\mathbb{R}^{K\times512}$, respectively, for subsequent text-conditioned memory reading and cooperative soft prompt generation.

\subsection{Text-conditioned Memory Readout and Cooperative Soft Prompts}
\label{sec:method_readout}

Given the visual memory bank $M$, the corresponding visual descriptor bank $V$, and the text representations $t_c$ and $q_c$, we perform text-conditioned memory reading by combining learned content-based attention with cosine similarity. The content score measures the compatibility between the projected text embedding and each spatially informed visual memory, while the cosine-similarity bias measures the similarity between the corresponding visual descriptor and the biomedical text embedding. Let $\widetilde{M}_j=\operatorname{LN}_M(M_j)$ denote the normalized visual memory. The memory reading weights are computed as:
\begin{equation}
\begin{aligned}
a_{cj}
&=\frac{
\left\langle
\psi_Q(\operatorname{LN}(q_c)),
\psi_K(\widetilde{M}_j)
\right\rangle
}{\sqrt{d}},
\quad
b_{cj}=\frac{v_j^\top t_c}{\tau},\\
\alpha_{cj}
&=\frac{\exp(a_{cj}+b_{cj})}
{\sum_{k=1}^{K}\exp(a_{ck}+b_{ck})}.
\end{aligned}
\end{equation}
where $\psi_Q$ and $\psi_K$ denote the learnable query and key projections of the memory reading module, respectively. $a_{cj}$ denotes the learned content score, and $b_{cj}$ denotes the cosine-similarity bias with a temperature parameter $\tau=0.20$. Since both $v_j$ and $t_c$ are unit-normalized, their inner product corresponds to cosine similarity. The softmax is applied along the memory dimension, yielding the target-conditioned reading weights $\alpha_{cj}$.

The visual memories are subsequently aggregated according to the reading weights and combined with the projected text embedding through a residual connection. The resulting representation is further refined by a feed-forward residual block:
\begin{equation}
\begin{aligned}
z_c
&=q_c+\psi_O\left(
\sum_{j=1}^{K}\alpha_{cj}
\psi_V(\widetilde{M}_j)
\right),\\
r_c
&=\operatorname{LN}\left(
z_c+\operatorname{FFN}_r(\operatorname{LN}(z_c))
\right),
\end{aligned}
\end{equation}
where $\psi_V$ and $\psi_O$ denote the learnable value and output projections, respectively, and $\operatorname{FFN}_r$ denotes the feed-forward network of the memory reading module. Here, $z_c\in\mathbb{R}^{d}$ integrates the projected text embedding with the retrieved visual information, and $r_c\in\mathbb{R}^{d}$ denotes the refined target-conditioned representation shared by all soft prompts.

The cooperative soft prompts are generated by combining each visual memory with the shared representation and projected text embedding:
\begin{equation}
s_{cj}=\operatorname{Head}([M_j;r_c;q_c]), 
\quad j=1,\ldots,K,
\end{equation}
where $\operatorname{Head}$ denotes a shared prompt generation head consisting of layer normalization and an MLP with dimensions $3d\rightarrow d\rightarrow d$. The resulting prompts are stacked into $S_c\in\mathbb{R}^{K\times d}$ and supplied to the frozen mask decoder as sparse prompt embeddings.

\subsection{Loss Function}
\label{sec:loss_function}

To address foreground--background imbalance, we combine binary cross-entropy (BCE) and soft Dice losses. Let $\mathcal{Q}$ denote the set of valid image--target pairs in a training batch, and $\mathcal{Q}_{+}$ its subset with nonempty ground-truth masks. The BCE loss is defined as
\begin{equation}
\mathcal{L}_{\mathrm{BCE}}
=\frac{1}{|\mathcal{Q}|}
\sum_{(i,c)\in\mathcal{Q}}
\operatorname{BCE}(\ell_{i,c},y_{i,c}),
\end{equation}
where $\operatorname{BCE}$ denotes the pixel-averaged binary cross-entropy with logits. The Dice loss is computed only for nonempty targets:
\begin{equation}
\mathcal{L}_{\mathrm{Dice}}
=\frac{1}{|\mathcal{Q}_{+}|}
\sum_{(i,c)\in\mathcal{Q}_{+}}
\left(
1-\frac{2\sum_u p_{i,c,u}y_{i,c,u}+\epsilon}
{\sum_u p_{i,c,u}+\sum_u y_{i,c,u}+\epsilon}
\right),
\end{equation}
where $p_{i,c}=\sigma(\ell_{i,c})$, $u$ indexes pixels, and $\epsilon$ is a smoothing constant. For empty targets, additional BCE supervision is applied to suppress false-positive responses.

\section{Experiments}
\label{sec:experiments}

\subsection{Experimental Setup}
\label{subsec:experimental-setup}

\textbf{Datasets and targets.}
We evaluated GroupMedSAM on five medical image segmentation datasets covering MRI, CT, and fundus imaging. The UK Biobank (UKBB) cardiac dataset~\cite{ukbb} comprised short-axis cine MRI scans from 600 subjects, with 80\% used for training and 20\% for testing. For ACDC~\cite{ACDC}, we used the BiomedParse-preprocessed dataset~\cite{biomedparse}, comprising 150 patients, of whom 100 were used for training and 50 for testing. Both cardiac datasets included three segmentation targets: the left ventricular cavity (LV), myocardium (MYO), and right ventricular cavity (RV).
G1020~\cite{g1020} comprised 1,020 retinal fundus images annotated for the optic cup and optic disc, with 816 images used for training and 204 for testing. Two tasks were selected from the Medical Segmentation Decathlon (MSD)~\cite{msd}. MSD Liver comprised 131 contrast-enhanced abdominal CT cases annotated for the liver and liver tumor, while MSD BrainTumor comprised multimodal MRI scans from 484 patients with glioma, with non-enhancing and enhancing tumor regions as segmentation targets. For both MSD datasets, 80\% of cases were used for training and 20\% for testing. The volumetric datasets were split at the patient level to avoid data leakage between training and testing.

\begingroup
\makeatletter
\fontencoding{T1}\selectfont

\definecolor{groupfill}{rgb}{0.95294118,0.95294118,0.95294118}
\definecolor{trainedfill}{rgb}{0.91372549,0.95294118,0.98039216}
\definecolor{oursfill}{rgb}{0.85098039,0.90196078,0.96862745}
\definecolor{UKBBfill}{rgb}{0.84313725,0.90588235,0.98039216}
\definecolor{ACDCfill}{rgb}{0.87058824,0.87843137,0.96470588}
\definecolor{G1020fill}{rgb}{0.89803922,0.87450980,0.95294118}
\definecolor{Liverfill}{rgb}{0.94117647,0.87058824,0.95294118}
\definecolor{BrainTumorfill}{rgb}{0.97254902,0.84705882,0.92156863}
\definecolor{UKBBink}{rgb}{0.23137255,0.34117647,0.42745098}
\definecolor{ACDCink}{rgb}{0.27450980,0.32549020,0.40392157}
\definecolor{G1020ink}{rgb}{0.32549020,0.29803922,0.37647059}
\definecolor{Liverink}{rgb}{0.38823529,0.29019608,0.34117647}
\definecolor{BrainTumorink}{rgb}{0.43921569,0.27058824,0.32156863}
\let\jointtablebox\@tempboxa
\newcommand{\gmsRankOne}[1]{\textbf{#1}}
\newcommand{\gmsRankTwo}[1]{\underline{#1}}
\newcommand{\boundaryfontsize}{5.1}
\newcommand{\meanboundary}[4]{%
  #1\kern.65pt%
  \makebox[0pt][l]{\raisebox{2pt}[0pt][0pt]{\fontsize{5}{5}\selectfont #2}}%
  \raisebox{-1.5pt}[0pt][0pt]{\fontsize{\boundaryfontsize}{6}\selectfont (#3\,/\,#4)}}

\global\let\gms@rowcolor\@empty
\global\let\gms@cellcolor\@empty
\def\rowcolor#1{\noalign{\gdef\gms@rowcolor{#1}}}
\def\cellcolor#1{\gdef\gms@cellcolor{#1}}
\def\datasethead#1#2{\cellcolor{#1fill}\textcolor{#1ink}{\textbf{#2}}}
\protected\def\gms@cellbegin#1{%
  \setbox\z@\hbox\bgroup
    \ifcase#1\hskip0pt plus.5fill\kern0pt\fi
    \ifnum#1=2 \hskip0pt plus1fill\kern0pt\fi
    \ignorespaces}
\protected\def\gms@cellend#1{%
    \unskip
    \ifcase#1\hskip0pt plus.5fill\or\hskip0pt plus1fill\fi
  \egroup
  \begingroup
    \let\gms@activecolor\gms@rowcolor
    \ifx\gms@cellcolor\@empty\else
      \let\gms@activecolor\gms@cellcolor
    \fi
    \ifx\gms@activecolor\@empty\else
      \color{\gms@activecolor}%
      \kern-\tabcolsep
      \leaders\vrule\hskip\dimexpr\wd\z@+2\tabcolsep\relax plus1fill
      \kern-\tabcolsep
      \hskip-\wd\z@ plus-1fill
    \fi
  \endgroup
  \global\let\gms@cellcolor\@empty
  \unhbox\z@}
\def\@tabclassz{%
  \ifcase\@lastchclass\@acolampacol\or\@ampacol\or\or\or
    \@addamp\or\@acolampacol\or\@firstampfalse\@acol\fi
  \edef\@preamble{\@preamble{%
    \noexpand\gms@cellbegin{\the\@chnum}\@sharp
    \noexpand\gms@cellend{\the\@chnum}}}}
\protected\def\ialign{\everycr{\noalign{\global\let\gms@rowcolor\@empty}}%
  \tabskip\z@skip\halign}
\makeatother

\begin{table*}[!tp]
\centering
\caption{Segmentation performance across five datasets. Mean Dice is averaged across target classes. Blue rows indicate dataset-trained models, with GroupMedSAM in darker blue. Bold and underlined values denote the best and second-best mean Dice among text-guided models, respectively. Values below Mean indicate ASSD/HD95 in original-image pixels, computed from pooled bidirectional boundary distances for nonempty mask pairs and averaged across classes. Paired case-level Wilcoxon signed-rank tests against GroupMedSAM with Holm correction within each dataset: $^{*}p<0.05$, $^{**}p<0.01$, $^{***}p<0.001$. Non-enh. and Enh. denote non-enhancing and enhancing tumor.}
\label{tab:five-dataset-benchmark}
\fontsize{7}{9}\selectfont
\setlength{\tabcolsep}{0.90pt}
\renewcommand{\arraystretch}{1.21}
\begin{lrbox}{\jointtablebox}
\begin{tabular}{@{}lcccc@{\hspace{1.25pt}}cccc@{\hspace{1.25pt}}ccc@{\hspace{1.25pt}}ccc@{\hspace{1.25pt}}ccc@{}}
\toprule
 & \multicolumn{4}{c}{\datasethead{UKBB}{UKBB}} & \multicolumn{4}{c}{\datasethead{ACDC}{ACDC}} & \multicolumn{3}{c}{\datasethead{G1020}{G1020}} & \multicolumn{3}{c}{\datasethead{Liver}{Liver}} & \multicolumn{3}{c}{\datasethead{BrainTumor}{BrainTumor}} \\
\textbf{Methods} & \datasethead{UKBB}{LV} & \datasethead{UKBB}{MYO} & \datasethead{UKBB}{RV} & \datasethead{UKBB}{Mean} & \datasethead{ACDC}{LV} & \datasethead{ACDC}{MYO} & \datasethead{ACDC}{RV} & \datasethead{ACDC}{Mean} & \datasethead{G1020}{Cup} & \datasethead{G1020}{Disc} & \datasethead{G1020}{Mean} & \datasethead{Liver}{Liver} & \datasethead{Liver}{Tumor} & \datasethead{Liver}{Mean} & \datasethead{BrainTumor}{Non-enh.} & \datasethead{BrainTumor}{Enh.} & \datasethead{BrainTumor}{Mean} \\
\midrule
\rowcolor{groupfill}\multicolumn{18}{c}{\textbf{Box-prompted models}} \\
LiteMedSAM & 91.57 & 4.97 & 80.42 & \meanboundary{58.98}{***}{1.5}{3.3} & 94.58 & 11.34 & 92.64 & \meanboundary{66.19}{***}{5.8}{14.6} & 79.58 & 76.94 & \meanboundary{78.26}{***}{8.0}{24.1} & 93.11 & 35.87 & \meanboundary{64.49}{***}{15.5}{48.7} & 48.84 & 66.19 & \meanboundary{57.52}{***}{13.8}{41.0} \\
MedSAM2 & 92.63 & 76.85 & 87.40 & \meanboundary{85.63}{*}{0.8}{2.1} & 93.91 & 85.65 & 92.59 & \meanboundary{90.72}{***}{3.0}{8.2} & 88.66 & 83.87 & \meanboundary{86.26}{**}{6.5}{21.9} & 92.45 & 49.44 & \meanboundary{70.94}{***}{13.9}{46.4} & 66.82 & 34.68 & \meanboundary{50.75}{***}{7.8}{24.8} \\
SAM2 & 88.04 & 56.81 & 85.45 & \meanboundary{76.77}{***}{1.3}{3.3} & 89.89 & 60.89 & 87.73 & \meanboundary{79.50}{***}{6.8}{19.3} & 78.08 & 68.40 & \meanboundary{73.24}{***}{9.4}{25.1} & 91.25 & 51.96 & \meanboundary{71.61}{***}{18.6}{59.9} & 45.48 & 74.24 & \meanboundary{59.86}{***}{12.5}{38.2} \\
IMIS-Net & 89.98 & 74.85 & 84.96 & \meanboundary{83.26}{*}{1.0}{2.7} & 86.23 & 80.07 & 85.22 & \meanboundary{83.84}{*}{5.5}{16.7} & 86.88 & 76.42 & \meanboundary{81.65}{***}{7.2}{21.2} & 85.50 & 41.25 & \meanboundary{63.38}{***}{19.6}{57.6} & 45.70 & 73.42 & \meanboundary{59.56}{***}{11.0}{32.8} \\
\rowcolor{trainedfill}
LiteMedSAM-LoRA & 94.70 & 86.14 & 89.43 & \meanboundary{90.09}{***}{0.6}{1.5} & 95.57 & 90.10 & 95.16 & \meanboundary{93.61}{***}{2.2}{5.7} & 90.15 & 91.80 & \meanboundary{90.97}{***}{3.8}{10.1} & 95.47 & 74.92 & \meanboundary{85.19}{***}{6.2}{24.1} & 59.00 & 68.79 & \meanboundary{63.89}{*}{7.9}{26.0} \\
\rowcolor{trainedfill}
LiteMedSAM FullFT & 95.06 & 87.71 & 90.29 & \meanboundary{91.02}{***}{0.6}{1.4} & 96.54 & 91.19 & 95.98 & \meanboundary{94.57}{***}{1.8}{4.9} & 94.79 & 94.31 & \meanboundary{94.55}{***}{2.3}{6.9} & 95.36 & 78.02 & \meanboundary{86.69}{***}{6.9}{27.2} & 54.36 & 69.24 & \meanboundary{61.80}{**}{7.8}{25.5} \\
\midrule
\rowcolor{groupfill}\multicolumn{18}{c}{\textbf{Text-guided models}} \\
IMIS-Net & 42.89 & 42.18 & 43.30 & \meanboundary{42.79}{***}{10.2}{20.6} & 72.84 & 53.66 & 45.96 & \meanboundary{57.49}{***}{25.2}{58.7} & 29.35 & 32.88 & \meanboundary{31.12}{***}{88.0}{148.9} & 25.83 & 0.02 & \meanboundary{12.92}{***}{247.4}{351.3} & 3.33 & 4.23 & \meanboundary{3.78}{***}{134.0}{202.2} \\
SAM3 & 86.25 & 79.51 & 57.35 & \meanboundary{74.37}{***}{2.8}{6.4} & 87.22 & 84.37 & 84.03 & \meanboundary{85.21}{}{5.6}{18.5} & 22.55 & 36.14 & \meanboundary{29.35}{***}{16.5}{46.3} & 77.73 & 1.01 & \meanboundary{39.37}{***}{33.4}{106.0} & 51.43 & 80.48 & \meanboundary{65.95}{}{12.7}{41.3} \\
\rowcolor{trainedfill}
BiomedParse & 93.73 & 85.48 & 79.75 & \meanboundary{\gmsRankOne{86.32}}{***}{1.0}{2.6} & 94.99 & 89.04 & 91.80 & \meanboundary{\gmsRankOne{91.94}}{***}{2.9}{8.1} & 86.53 & 90.52 & \meanboundary{\gmsRankOne{88.53}}{***}{4.2}{10.4} & 79.57 & 71.75 & \meanboundary{\gmsRankOne{75.66}}{}{27.3}{77.7} & 61.67 & 83.02 & \meanboundary{\gmsRankOne{72.35}}{***}{7.9}{27.8} \\
\rowcolor{trainedfill}
OpenWorldSAM & 89.68 & 73.37 & 71.75 & \meanboundary{78.27}{***}{1.5}{3.8} & 88.01 & 71.56 & 79.09 & \meanboundary{79.55}{***}{9.1}{23.4} & 68.03 & 71.33 & \meanboundary{69.68}{***}{17.9}{44.7} & 88.28 & 30.78 & \meanboundary{59.53}{***}{53.8}{127.7} & 41.70 & 72.25 & \meanboundary{56.97}{***}{22.0}{56.8} \\
\rowcolor{oursfill}
\textbf{GroupMedSAM} & 89.89 & 77.70 & 76.47 & \meanboundary{\gmsRankTwo{81.35}}{}{1.4}{3.4} & 93.03 & 82.29 & 85.19 & \meanboundary{\gmsRankTwo{86.84}}{}{4.9}{13.1} & 80.46 & 85.17 & \meanboundary{\gmsRankTwo{82.82}}{}{7.5}{18.6} & 92.77 & 49.91 & \meanboundary{\gmsRankTwo{71.34}}{}{37.8}{96.6} & 55.42 & 78.03 & \meanboundary{\gmsRankTwo{66.72}}{}{11.2}{35.1} \\
\midrule
\rowcolor{trainedfill}
nnU-Net (no prompt) & 94.02 & 87.08 & 82.91 & \meanboundary{88.00}{***}{0.8}{2.1} & 94.34 & 89.85 & 91.48 & \meanboundary{91.89}{***}{2.3}{6.9} & 85.31 & 90.31 & \meanboundary{87.81}{***}{4.4}{10.9} & 95.57 & 67.42 & \meanboundary{81.50}{***}{13.0}{42.2} & 58.46 & 83.27 & \meanboundary{70.86}{***}{8.5}{29.1} \\
\bottomrule
\end{tabular}
\end{lrbox}
\typeout{LAYOUT_TABLEWIDTH=\the\wd\jointtablebox}
\typeout{LAYOUT_TABLEBODYHEIGHT=\the\dimexpr\ht\jointtablebox+\dp\jointtablebox\relax}
\usebox{\jointtablebox}
\end{table*}

\makeatletter
\global\let\gms@rowcolor\@undefined
\global\let\gms@cellcolor\@undefined
\makeatother
\endgroup

\begin{figure*}[!t]
\centering
\includegraphics[width=\textwidth]{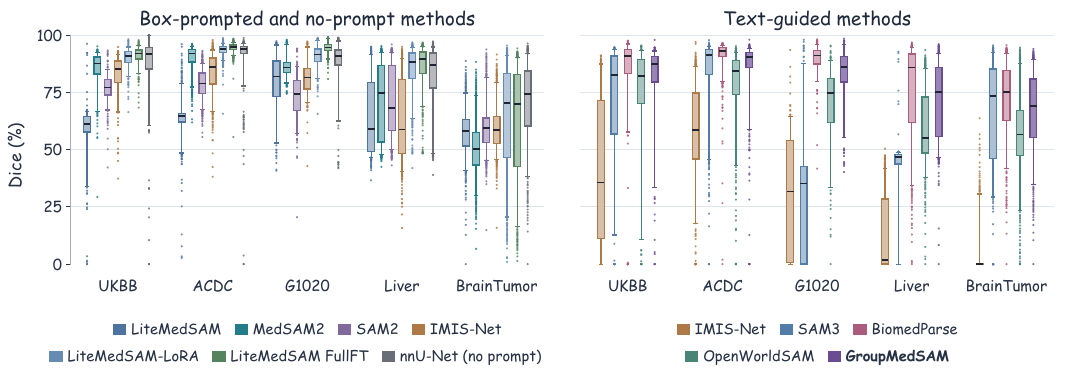}
\caption{Distribution of case-level Dice scores across five medical datasets. Left: box-prompted and prompt-free methods. Right: text-guided methods. Boxes indicate the interquartile range with median lines, and whiskers extend from the 5th to the 95th percentile.}
\label{fig:dice-distribution}
\end{figure*}

\textbf{Training and inference.}
Five-fold cross-validation was performed exclusively within the training partition for model configuration selection.
Following configuration selection, a separate adapter was trained for each dataset on its entire training partition for 500 epochs using AdamW with an initial learning rate of $10^{-4}$, a weight decay of 0.01, and a batch size of 64.
Training used FP32 precision on a single NVIDIA GeForce RTX 4090 GPU with 24 GB of memory. The final checkpoint was evaluated on the held-out test set. 
We resized each 2D image to a longest side of 256 pixels, applied image-wise min--max normalization, and padded it to \(256\times256\). Random horizontal and vertical flips were applied jointly to the images and corresponding masks. Canonical class names were used to construct text prompts following the template defined in Section~\ref{sec:problem_setting}.
The BCE and Dice losses defined in Section~\ref{sec:loss_function} were both weighted by 1.0, while the additional BCE loss for empty targets was weighted by 0.05.

\textbf{Comparison settings.}
We compared GroupMedSAM with box-prompted, text-guided, and conventional supervised segmentation models. LiteMedSAM, MedSAM2, SAM2, and IMIS-Net (box) were evaluated using pretrained checkpoints without further dataset-specific adaptation, while LiteMedSAM-LoRA and LiteMedSAM-FullFT were trained on the corresponding training partitions. All box-prompted models received target-specific ground-truth bounding boxes in the main benchmark.
For text-guided segmentation, IMIS-Net (text) and SAM3 were evaluated using pretrained checkpoints. OpenWorldSAM~\cite{openworldsam} and BiomedParse~\cite{biomedparse} served as in-domain references, with additional fine-tuning on the target datasets following their respective official training procedures. We also included nnU-Net 2D~\cite{nnunet}, trained on each dataset, as a supervised segmentation baseline.

\subsection{Overall Segmentation Performance and Efficiency}
\label{subsec:overall-performance}

GroupMedSAM consistently improved mean Dice over the original box-prompted LiteMedSAM across all five datasets while keeping its segmentation backbone frozen (Table~\ref{tab:five-dataset-benchmark}). Among text-guided methods, GroupMedSAM consistently outperformed IMIS-Net, SAM3, and OpenWorldSAM in mean Dice and HD95, ranking second only to BiomedParse in mean Dice, with improvements in ASSD in nearly all comparisons with these three methods. Although the dataset-adapted box-prompted models achieved higher segmentation accuracy on several datasets, GroupMedSAM outperformed both LiteMedSAM-LoRA and LiteMedSAM-FullFT on BrainTumor.  The case-level distributions in Fig.~\ref{fig:dice-distribution} further show that GroupMedSAM generally maintains high median Dice scores. However, the wider distributions on the pathological segmentation tasks indicate that accurately delineating complex lesions remains challenging, even with explicit textual guidance.

OpenWorldSAM provides a particularly relevant comparison, as both methods introduce text guidance into a frozen segmentation backbone through lightweight adapters with comparable numbers of trainable parameters (4.48M and 4.64M, respectively). However, OpenWorldSAM relies on an additional large, jointly pretrained vision--language encoder to obtain image-conditioned textual representations, whereas GroupMedSAM establishes visual--textual correspondence directly using the visual features already extracted by the segmentation backbone. Despite its substantially smaller total model size, GroupMedSAM improved mean Dice over OpenWorldSAM by 3.08--13.14 percentage points across the five datasets, with statistically significant improvements on all five benchmarks. These results demonstrate that effective text-guided segmentation can be achieved without relying on an additional large, jointly pretrained vision--language encoder.

This architectural difference is also reflected in computational efficiency. As shown in Fig.~\ref{fig:online-efficiency}, GroupMedSAM achieved the lowest inference latency, FLOPs, and peak GPU memory usage among the evaluated text-guided models.  By decoupling visual and textual encoding, GroupMedSAM allows text embeddings to be reused across images and structured visual memories to be shared across different target queries, reducing repeated computation during text-guided segmentation.
To further assess adaptation efficiency, we measured the cumulative training time required to reach the best validation Dice on UKBB using the same RTX 4090 GPU. GroupMedSAM required 0.35 hours, compared with 0.63 hours for LiteMedSAM-LoRA, 0.12 hours for LiteMedSAM-FullFT, 4.97 hours for BiomedParse, and 10.18 hours for OpenWorldSAM. Together, these results demonstrate a favorable balance between segmentation accuracy and computational efficiency through lightweight adaptation of independently pretrained visual and textual representations.

\subsection{Target Disambiguation in Shared Regions}
\label{subsec:shared-region-disambiguation}

We evaluated target confusion between Target1 and Target2, corresponding to LV and MYO on UKBB and ACDC, optic cup and disc on G1020, tumor and liver on Liver, and non-enhancing and enhancing tumor on BrainTumor, respectively. Directional confusion is defined as $C_{A\rightarrow B}=|P_A\cap G_B|/|G_B|$, where $P_A$ is the predicted mask for target $A$ and $G_B$ is the ground-truth mask of target $B$. Confusion is computed in both directions and averaged across test images, with empty denominators contributing zero. Mean confusion denotes the average of the two directions.

\begin{figure*}[!t]
\centering
\includegraphics[width=0.99\textwidth]{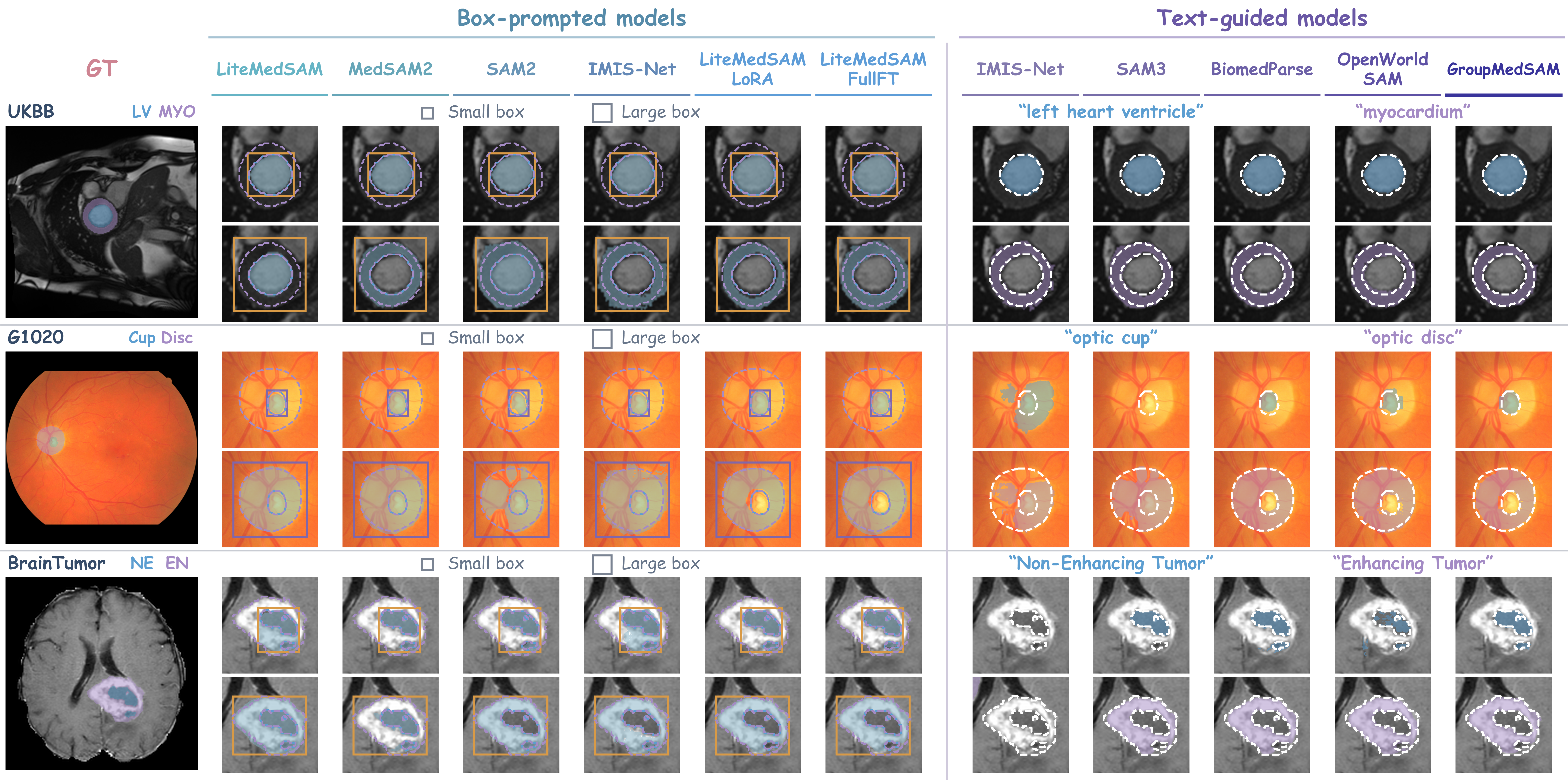}
\caption{Qualitative comparison of box-prompted and text-guided segmentation in shared regions. Upper and lower rows correspond to small and large boxes or the first and second text queries, respectively. Colored overlays show predictions, and rectangles indicate input boxes. Blue and purple contours show the ground-truth boundaries of both targets, while white dashed contours show those of the queried target. NE and EN denote non-enhancing and enhancing tumor.}
\label{fig:shared-roi-cases}
\end{figure*}

\begin{table}[!t]
\centering
\caption{Directional target confusion (\%) across five datasets. Small and Large denote the bounding boxes of Target1 and Target2, respectively, expanded by 5\% on each side. Target1 and Target2 denote the corresponding text queries. Lower values indicate less confusion.}
\label{tab:shared-roi-disambiguation}
\footnotesize
\setlength{\tabcolsep}{1pt}\renewcommand{\arraystretch}{1.16}
\begin{tabular*}{\linewidth}{@{\extracolsep{\fill}}llccccc@{}}
\toprule
\textbf{Method} & \textbf{Prompt}
& \textbf{UKBB}
& \textbf{ACDC}
& \textbf{G1020}
& \textbf{Liver}
& \shortstack{\textbf{Brain}\\\textbf{Tumor}} \\
\midrule
LiteMedSAM
 & Small & 3.75 & 3.22 & 1.97 & 17.67 & 60.76 \\
 & Large & 78.82 & 88.95 & 77.41 & 57.68 & 83.70 \\
\midrule
LiteMedSAM-LoRA
 & Small & 8.40 & 3.26 & 1.83 & 2.43 & 25.53 \\
 & Large & 4.46 & 6.41 & 14.43 & 36.42 & 78.14 \\
\midrule
LiteMedSAM-FullFT
 & Small & 6.07 & 4.51 & 0.36 & 3.36 & 20.80 \\
 & Large & 5.26 & 2.94 & 14.97 & 34.01 & 72.53 \\
\midrule
SAM3
 & Target1 & 2.84 & 5.18 & 0.00 & 0.02 & 4.06 \\
 & Target2 & 8.97 & 3.46 & 42.65 & 47.31 & 16.83 \\
\midrule
BiomedParse
 & Target1 & 4.61 & 5.74 & 9.68 & 3.54 & 14.47 \\
 & Target2 & 5.01 & 3.91 & 10.90 & 32.61 & 17.03 \\
\midrule
OpenWorldSAM
 & Target1 & 8.79 & 11.18 & 20.72 & 16.24 & 50.61 \\
 & Target2 & 13.88 & 15.70 & 22.53 & 64.63 & 58.28 \\
\midrule
Standard CA
 & Target1 & 3.10 & 2.78 & 2.64 & 2.50 & 14.19 \\
 & Target2 & 5.84 & 6.31 & 23.18 & 44.22 & 33.82 \\
\midrule
\textbf{GroupMedSAM}
 & Target1 & 4.47 & 2.36 & 3.82 & 0.84 & 8.50 \\
 & Target2 & 4.87 & 6.98 & 16.16 & 35.59 & 21.58 \\
\bottomrule
\end{tabular*}
\end{table}

\begin{figure}[!t]
    \centering
    \includegraphics[width=\columnwidth]{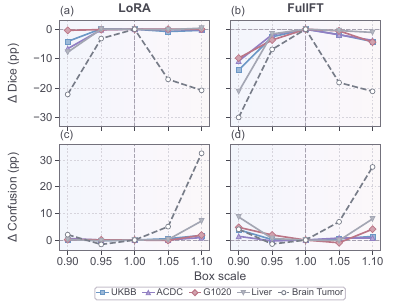}
    \caption{Sensitivity to box scaling across five datasets for LiteMedSAM-LoRA (a,c) and LiteMedSAM-FullFT (b,d). Target-specific GT boxes are scaled about their centers with fixed aspect ratios. Changes in Dice (a,b) and target confusion (c,d), averaged over two targets, are reported in percentage points relative to the original boxes (scale = 1.0).}
    \label{fig:box-perturbation}
\end{figure}

As illustrated in Fig.~\ref{fig:shared-roi-cases} and quantified in Table~\ref{tab:shared-roi-disambiguation}, the original LiteMedSAM exhibited strongly asymmetric target confusion, particularly when larger bounding boxes encompassed multiple structures. Nevertheless, dataset-specific adaptation through LoRA or full fine-tuning substantially alleviated this ambiguity on several datasets, demonstrating that geometric cues can effectively distinguish targets through supervised adaptation. This raises the question of how strongly such discrimination depends on bounding-box accuracy.

As shown in Fig.~\ref{fig:box-perturbation}, LoRA was generally more tolerant of box contraction than full fine-tuning, while both models exhibited substantial sensitivity to perturbations on BrainTumor. Notably, expanding the bounding boxes to a scale of 1.05 reduced their mean Dice by approximately 17 and 18 percentage points, respectively. Moreover, stable segmentation accuracy did not necessarily indicate stable target discrimination. On Liver, expanding the boxes to a scale of 1.10 had little effect on the mean Dice of LoRA but increased mean confusion by 7.17 percentage points. These observations indicate that the effectiveness of geometric prompting remains dependent on the accuracy of spatial guidance, even after dataset-specific adaptation. In practice, this places considerable demands on users to accurately localize the intended structures and requires image-specific spatial prompts for each target.

In contrast, text prompts explicitly specify target identity and can be reused across images containing the same target structures, removing the need for repeated image-specific prompting. GroupMedSAM achieved lower mean confusion than both adapted LiteMedSAM variants on three of the five datasets. Compared with other text-guided approaches, GroupMedSAM consistently reduced confusion in both directions relative to OpenWorldSAM, alongside consistent improvements in mean Dice. GroupMedSAM provides a lightweight means of exploiting this alternative source of guidance, particularly when geometric cues alone are insufficient for reliable target discrimination.

\subsection{Effectiveness of Structured Visual Memories}
\label{subsec:structured-memories}

\begin{figure*}[!t]
\centering
\includegraphics[width=\textwidth]{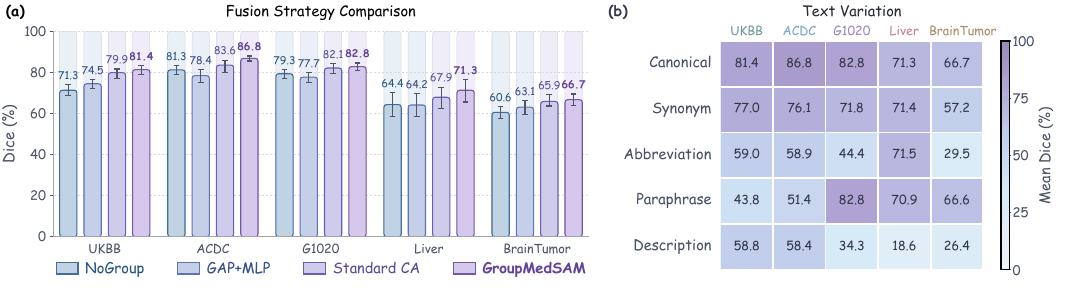}
\caption{(a) Comparison of fusion strategies across five datasets, with mean Dice scores and 95\% confidence intervals. Standard CA and GroupMedSAM have matched trainable parameter budgets (4.642M and 4.639M, respectively). (b) Effect of text prompt variations, including canonical names, synonyms, abbreviations, paraphrases, and clinical descriptions.}
\label{fig:fusion-language}
\end{figure*}

Standard cross-attention allows the text query to directly access all spatial image features, raising the question of whether constructing a compact visual memory bank is beneficial for text-conditioned prompt generation. As shown in Fig.~\ref{fig:fusion-language}(a), Standard CA consistently outperformed NoGroup and GAP+MLP across the five datasets. Nevertheless, GroupMedSAM, which performs text-conditioned reading over only five visual memories, further improved mean Dice by 0.69--3.43 percentage points over the parameter-matched Standard CA. This suggests that the effectiveness of visual--textual interaction depends not only on the number of visual tokens but also on how visual information is organized before interaction.

The results in Tables~\ref{tab:ukbb-component-ablation} and~\ref{tab:group-configuration-ablation} further indicate that the benefit of structured memories cannot be attributed to feature aggregation alone. With the same number of final groups, progressive grouping improved mean Dice from 79.65\% with direct grouping to 81.35\% with the full hierarchy. Among the component ablations, replacing competitive assignment and removing pooled positional encoding produced particularly pronounced performance reductions on both UKBB and G1020. Removing the context output residual also reduced segmentation accuracy, suggesting that pooled visual features benefit from retaining the contextual representations of their groups. Together, these results highlight the importance of visual organization and the preservation of contextual and positional information in memory construction.

\begin{table}[!t]
\centering
\caption{Ablation of core design choices on UKBB and G1020. ClassID replaces BiomedCLIP text embeddings with learnable 512-dimensional class embeddings. Bold indicates the best result in each column.}
\label{tab:ukbb-component-ablation}
\begin{tabular}{@{}lcc@{}}
\toprule
\textbf{Methods}
& \textbf{UKBB} $\uparrow$
& \textbf{G1020} $\uparrow$ \\
\midrule
Assignment $\rightarrow$ spatial softmax
& 79.52 & 79.73 \\
w/o context output residual
& 79.61 & 81.50 \\
w/o pooled positional encoding
& 79.24 & 80.40 \\
w/o shared memory readout
& 80.69 & 81.60 \\
w/o cosine bias
& 80.00 & 80.51 \\
Text embedding $\rightarrow$ ClassID
& 80.19 & 81.11 \\
\textbf{GroupMedSAM}
& \textbf{81.35} & \textbf{82.82} \\
\bottomrule
\end{tabular}
\end{table}

\begin{table}[!htbp]
\centering
\caption{Ablation of grouping hierarchy, group number, and prompt configuration on UKBB. GroupMedSAM uses the $64\to32\to16\to5$ hierarchy with five final groups and five soft prompts. Bold marks the best result.}
\label{tab:group-configuration-ablation}
\begin{tabular}{@{}llc@{}}
\toprule
\textbf{Setting} & \textbf{Configuration} & \textbf{Dice (\%)} $\uparrow$ \\
\midrule
\multirow{3}{*}{Grouping hierarchy} & $4096\rightarrow5$ (direct) & 79.65 \\
 & $64\rightarrow5$ & 80.05 \\
 & $64\rightarrow32\rightarrow5$ & 80.59 \\
\midrule
\multirow{4}{*}{Number of groups} & $K=1$ & 79.63 \\
 & $K=3$ & 79.81 \\
 & $K=8$ & 80.24 \\
 & $K=16$ & 81.00 \\
\midrule
Prompt configuration & 1 prompt & 78.33 \\
\midrule
\multicolumn{2}{@{}l}{\textbf{GroupMedSAM}} & \textbf{81.35} \\
\bottomrule
\end{tabular}
\end{table}

Increasing the number of visual memories, however, was not consistently beneficial. On UKBB, a single group yielded a mean Dice of 79.63\%, compared with 81.35\% using five groups. With only one memory, the readout cannot selectively weight different visual representations according to the requested target. Nevertheless, increasing the number of groups beyond five did not further improve segmentation. These observations suggest that increasing the number of visual memories alone is insufficient to improve segmentation, emphasizing the importance of how these memories are constructed and utilized. The consistent performance reductions after removing the cosine bias or shared memory readout further support the use of semantic similarity and shared target information when exploiting individual memories. 

Moreover, the single-prompt configuration achieved a lower mean Dice of 78.33\%, suggesting that relying solely on an aggregated target representation limits the effective utilization of individual visual memories. Supporting our proposed design, combining each visual memory with the shared target-conditioned representation and projected text embedding allows the cooperative prompts to preserve diverse visual cues while maintaining a consistent target identity, so that complementary information can jointly guide the segmentation process.

\subsection{Text Conditioning and Query Wording}
\label{subsec:query-wording}

Changing the target in a shared region asks the model to select a different structure. Pretrained text embeddings encode semantic relationships between different linguistic expressions, potentially enabling generalization beyond the canonical class names used during training. As shown in Fig.~\ref{fig:fusion-language}(b), paraphrases preserved segmentation accuracy on G1020 and BrainTumor, while Liver maintained comparable performance across synonyms, abbreviations, and paraphrases. However, linguistic variations generally reduced performance on the cardiac datasets, and clinical descriptions yielded substantially lower accuracy across all five datasets. These results indicate that GroupMedSAM can accommodate unseen expressions of known targets, although its ability to do so varies considerably across datasets and query formulations.

To separate the role of class identity from that of pretrained language knowledge, we replaced the BiomedCLIP text embeddings with learnable 512-dimensional class embeddings (ClassID) while retaining the same adapter architecture. As shown in Table~\ref{tab:ukbb-component-ablation}, ClassID achieved competitive performance on both UKBB and G1020, while pretrained text embeddings further improved mean Dice by 1.16 and 1.71, respectively.

In the wording experiment, different expressions of the same target could produce different segmentation results even when the visual memories remained unchanged. Taken together, these experiments suggest that visual memories provide image-specific information for segmentation, while the representation of the requested target influences how the adapter utilizes this information. Pretrained textual representations not only improve segmentation accuracy over learned class embeddings but also allow a degree of generalization to alternative expressions.

\section{Conclusion}
\label{sec:conclusion}

GroupMedSAM enables class-specific text-guided segmentation for LiteMedSAM while keeping the segmentation backbone fully frozen. 
Through a lightweight adapter with 4.64M trainable parameters, GroupMedSAM organizes dense image features into structured visual memories that can be reused across different target queries and integrates them with BiomedCLIP text embeddings to generate cooperative soft prompts. Across five heterogeneous benchmarks, GroupMedSAM achieves a favorable balance between segmentation accuracy and computational efficiency compared with substantially larger text-guided models. Furthermore, by explicitly specifying target identity through text rather than relying solely on spatial localization, GroupMedSAM alleviates the ambiguity of geometric prompting when nested anatomical structures or multiple pathological targets occupy the same image region. These findings demonstrate the potential of structured visual memories for efficient text-guided adaptation of existing medical segmentation foundation models.

\textbf{Limitations.}
While retaining a frozen segmentation backbone enables parameter-efficient adaptation, it restricts the adaptation of underlying visual representations to challenging segmentation targets. Although text prompting provides explicit target identity, accurately delineating complex and low-contrast structures remains challenging, and target confusion is not entirely eliminated. Moreover, GroupMedSAM remains sensitive to query wording despite its ability to accommodate certain alternative expressions. Our current evaluation focuses on dataset-specific adaptation, leaving cross-dataset generalization and segmentation of unseen target classes unexplored.

\textbf{Future work.}
Promising directions include: (i) improving target discrimination and boundary delineation in spatially ambiguous regions by refining visual memory construction and target-conditioned prompt generation; (ii) applying the proposed adaptation framework to stronger medical segmentation backbones; and (iii) improving robustness to linguistic variations and exploring cross-dataset generalization and open-vocabulary medical image segmentation.

\IEEEtriggeratref{1}
\IEEEtriggercmd{\enlargethispage{\baselineskip}}

\bibliographystyle{IEEEtran}
\bibliography{refs}

@inproceedings{sam,
  title={Segment anything},
  author={Kirillov, Alexander and Mintun, Eric and Ravi, Nikhila and Mao, Hanzi and Rolland, Chloe and Gustafson, Laura and Xiao, Tete and Whitehead, Spencer and Berg, Alexander C and Lo, Wan-Yen and others},
  booktitle={Proceedings of the IEEE/CVF international conference on computer vision},
  pages={4015--4026},
  year={2023}
}

@article{medsam,
  title={Segment anything in medical images},
  author={Ma, Jun and He, Yuting and Li, Feifei and Han, Lin and You, Chenyu and Wang, Bo},
  journal={Nature Communications},
  volume={15},
  number={1},
  pages={654},
  year={2024},
  publisher={Nature Publishing Group UK London}
}

@inproceedings{sam3,
  title={Sam 3: Segment anything with concepts},
  author={Carion, Nicolas and Gustafson, Laura and Hu, Yuan-Ting and Debnath, Shoubhik and Hu, Ronghang and Suris Coll-Vinent, Didac and Ryali, Chaitanya and Alwala, Kalyan Vasudev and Khedr, Haitham and Huang, Andrew and others},
  booktitle={International conference on learning representations},
  volume={2026},
  pages={138846--138923},
  year={2026}
}

@inproceedings{medclipsam,
  title={Medclip-sam: Bridging text and image towards universal medical image segmentation},
  author={Koleilat, Taha and Asgariandehkordi, Hojat and Rivaz, Hassan and Xiao, Yiming},
  booktitle={International conference on medical image computing and computer-assisted intervention},
  pages={643--653},
  year={2024},
  organization={Springer}
}

@article{biomedparse,
  title={A foundation model for joint segmentation, detection and recognition of biomedical objects across nine modalities},
  author={Zhao, Theodore and Gu, Yu and Yang, Jianwei and Usuyama, Naoto and Lee, Ho Hin and Kiblawi, Sid and Naumann, Tristan and Gao, Jianfeng and Crabtree, Angela and Abel, Jacob and others},
  journal={Nature methods},
  volume={22},
  number={1},
  pages={166--176},
  year={2025},
  publisher={Nature Publishing Group US New York}
}

@inproceedings{imis,
  title={Interactive medical image segmentation: A benchmark dataset and baseline},
  author={Cheng, Junlong and Fu, Bin and Ye, Jin and Wang, Guoan and Li, Tianbin and Wang, Haoyu and Li, Ruoyu and Yao, He and Cheng, Junren and Li, JingWen and others},
  booktitle={Proceedings of the IEEE/CVF Conference on Computer Vision and Pattern Recognition},
  pages={20841--20851},
  year={2025}
}

@article{descriptormedsam,
  title={DescriptorMedSAM: language-image fusion with multi-aspect text guidance for medical image segmentation},
  author={Zhang, Wenjie and Luo, Liming and He, Mengnan and Hai, Jiarui and Ye, Jiancheng},
  journal={Scientific Reports},
  volume={16},
  number={1},
  pages={3758},
  year={2026},
  publisher={Nature Publishing Group UK, London}
}

@article{ftpasam2,
  title={Text-prompted foundation-model segmentation of intrapartum fetal ultrasound: a controlled methodological study with F-TPA-SAM2},
  author={Yang, Zhiyuan and Meng, Qinghua and Jiang, Bentao and Liu, Dongren and Qiu, Jing},
  journal={Frontiers in Medicine},
  volume={13},
  pages={1889351},
  year={2026},
  publisher={Frontiers Media SA}
}

@article{litemedsam,
  title={Efficient medsams: Segment anything in medical images on laptop},
  author={Ma, Jun and Li, Feifei and Kim, Sumin and Asakereh, Reza and Le, Bao-Hiep and Nguyen-Vu, Dang-Khoa and Pfefferle, Alexander and Wei, Muxin and Gao, Ruochen and Lyu, Donghang and others},
  journal={arXiv preprint arXiv:2412.16085},
  year={2024}
}

@article{nnunet,
  title={nnU-Net: a self-configuring method for deep learning-based biomedical image segmentation},
  author={Isensee, Fabian and Jaeger, Paul F and Kohl, Simon AA and Petersen, Jens and Maier-Hein, Klaus H},
  journal={Nature methods},
  volume={18},
  number={2},
  pages={203--211},
  year={2021},
  publisher={Nature Publishing Group US, New York}
}

@misc{sammed2d,
      title={SAM-Med2D}, 
      author={Junlong Cheng and Jin Ye and Zhongying Deng and Jianpin Chen and Tianbin Li and Haoyu Wang and Yanzhou Su and Ziyan Huang and Jilong Chen and Lei Jiang and Hui Sun and Junjun He and Shaoting Zhang and Min Zhu and Yu Qiao},
      year={2023},
      eprint={2308.16184},
      archivePrefix={arXiv},
      primaryClass={cs.CV},
      url={https://arxiv.org/abs/2308.16184}, 
}

@inproceedings{sam2,
  title={Sam 2: Segment anything in images and videos},
  author={Ravi, Nikhila and Gabeur, Valentin and Hu, Yuan-Ting and Hu, Ronghang and Ryali, Chaitanya and Ma, Tengyu and Khedr, Haitham and R{\"a}dle, Roman and Rolland, Chloe and Gustafson, Laura and others},
  booktitle={International Conference on Learning Representations},
  volume={2025},
  pages={28085--28128},
  year={2025}
}

@article{medsam2,
    title={MedSAM2: Segment Anything in 3D Medical Images and Videos},
    author={Ma, Jun and Yang, Zongxin and Kim, Sumin and Chen, Bihui and Baharoon, Mohammed and Fallahpour, Adibvafa and Asakereh, Reza and Lyu, Hongwei and Wang, Bo},
    journal={arXiv preprint arXiv:2504.03600},
    year={2025}
}

@inproceedings{universeg,
  title={Universeg: Universal medical image segmentation},
  author={Butoi, Victor Ion and Ortiz, Jose Javier Gonzalez and Ma, Tianyu and Sabuncu, Mert R and Guttag, John and Dalca, Adrian V},
  booktitle={Proceedings of the IEEE/CVF International Conference on Computer Vision},
  pages={21438--21451},
  year={2023}
}

@article{groundedsam,
  title={Grounded sam: Assembling open-world models for diverse visual tasks},
  author={Ren, Tianhe and Liu, Shilong and Zeng, Ailing and Lin, Jing and Li, Kunchang and Cao, He and Chen, Jiayu and Huang, Xinyu and Chen, Yukang and Yan, Feng and others},
  journal={arXiv preprint arXiv:2401.14159},
  year={2024}
}

@inproceedings{textsam,
  title={Textsam-eus: Text prompt learning for sam to accurately segment pancreatic tumor in endoscopic ultrasound},
  author={Spiegler, Pascal and Koleilat, Taha and Harirpoush, Arash and Miller, Corey S and Rivaz, Hassan and Kersten-Oertel, Marta and Xiao, Yiming},
  booktitle={2025 IEEE/CVF International Conference on Computer Vision Workshops (ICCVW)},
  pages={959--968},
  year={2025},
  organization={IEEE}
}

@article{openworldsam,
  title={Openworldsam: Extending sam2 for universal image segmentation with language prompts},
  author={Xiao, Shiting Ginny and Kabra, Rishabh and Li, Yuhang and Lee, Donghyun and Carreira, Joao and Panda, Priyadarshini},
  journal={Advances in Neural Information Processing Systems},
  volume={38},
  pages={35507--35532},
  year={2026}
}

@article{seem,
  title={Segment everything everywhere all at once},
  author={Zou, Xueyan and Yang, Jianwei and Zhang, Hao and Li, Feng and Li, Linjie and Wang, Jianfeng and Wang, Lijuan and Gao, Jianfeng and Lee, Yong Jae},
  journal={Advances in neural information processing systems},
  volume={36},
  pages={19769--19782},
  year={2023}
}

@inproceedings{groupvit,
  title={Groupvit: Semantic segmentation emerges from text supervision},
  author={Xu, Jiarui and De Mello, Shalini and Liu, Sifei and Byeon, Wonmin and Breuel, Thomas and Kautz, Jan and Wang, Xiaolong},
  booktitle={Proceedings of the IEEE/CVF conference on computer vision and pattern recognition},
  pages={18134--18144},
  year={2022}
}

@article{slotattention,
  title={Object-centric learning with slot attention},
  author={Locatello, Francesco and Weissenborn, Dirk and Unterthiner, Thomas and Mahendran, Aravindh and Heigold, Georg and Uszkoreit, Jakob and Dosovitskiy, Alexey and Kipf, Thomas},
  journal={Advances in neural information processing systems},
  volume={33},
  pages={11525--11538},
  year={2020}
}

@article{ACDC,
  title={Deep learning techniques for automatic MRI cardiac multi-structures segmentation and diagnosis: is the problem solved?},
  author={Bernard, Olivier and Lalande, Alain and Zotti, Clement and Cervenansky, Frederick and Yang, Xin and Heng, Pheng-Ann and Cetin, Irem and Lekadir, Karim and Camara, Oscar and Ballester, Miguel Angel Gonzalez and others},
  journal={IEEE transactions on medical imaging},
  volume={37},
  number={11},
  pages={2514--2525},
  year={2018},
  publisher={ieee}
}

@inproceedings{g1020,
  title={G1020: A benchmark retinal fundus image dataset for computer-aided glaucoma detection},
  author={Bajwa, Muhammad Naseer and Singh, Gur Amrit Pal and Neumeier, Wolfgang and Malik, Muhammad Imran and Dengel, Andreas and Ahmed, Sheraz},
  booktitle={2020 International Joint Conference on Neural Networks (IJCNN)},
  pages={1--7},
  year={2020},
  organization={IEEE}
}

@article{msd,
  title={The medical segmentation decathlon},
  author={Antonelli, Michela and Reinke, Annika and Bakas, Spyridon and Farahani, Keyvan and Kopp-Schneider, Annette and Landman, Bennett A and Litjens, Geert and Menze, Bjoern and Ronneberger, Olaf and Summers, Ronald M and others},
  journal={Nature communications},
  volume={13},
  number={1},
  pages={4128},
  year={2022},
  publisher={Nature Publishing Group UK London}
}

@article{ukbb,
  title={UK biobank: an open access resource for identifying the causes of a wide range of complex diseases of middle and old age},
  author={Sudlow, Cathie and Gallacher, John and Allen, Naomi and Beral, Valerie and Burton, Paul and Danesh, John and Downey, Paul and Elliott, Paul and Green, Jane and Landray, Martin and others},
  journal={PLoS medicine},
  volume={12},
  number={3},
  pages={e1001779},
  year={2015},
  publisher={Public Library of Science San Francisco, CA USA}
}

@IEEEtranBSTCTL{TMIcontrol,
  CTLuse_forced_etal       = {yes},
  CTLmax_names_forced_etal = {6},
  CTLnames_show_etal       = {1}
}

\end{document}